\documentclass[10pt,twocolumn,letterpaper]{article}

\usepackage[letterpaper,top=18mm,bottom=19mm,left=16mm,right=16mm,columnsep=6.2mm]{geometry}
\usepackage{mathptmx}
\usepackage[T1]{fontenc}
\usepackage{microtype}
\usepackage{amsmath,amssymb,amsthm}
\usepackage{mathtools}
\usepackage{graphicx}
\usepackage{booktabs}
\usepackage{tabularx}
\usepackage[table]{xcolor}
\usepackage{caption}
\usepackage{hyperref}

\definecolor{iccvblue}{RGB}{24,72,138}
\definecolor{gainpos}{RGB}{15,118,110}
\definecolor{gainneg}{RGB}{180,83,9}
\definecolor{phystint}{RGB}{240,253,250}
\definecolor{venuetext}{RGB}{100,116,139}
\definecolor{panelbg}{RGB}{246,248,252}

\hypersetup{
  colorlinks=true,
  linkcolor=iccvblue,
  citecolor=iccvblue,
  urlcolor=iccvblue
}

\newcommand{\R}{\mathbb{R}}
\newcommand{\norm}[1]{\left\|#1\right\|}

\newcommand{\venue}[1]{\textcolor{venuetext}{\textsf{\scriptsize #1}}}
\newcommand{\cc}{\cellcolor{phystint}}

\begin{document}

\title{\Large\bfseries Rethinking Few-Shot Multimodal 3D Anomaly Detection:\\Physical $SO(2)$ Reference Coverage and Local Tangent Modeling}

\author{Ning Zhu\\Xi'an University of Technology}
\date{}
\maketitle

% =========================================================================
\begin{abstract}
Few-shot multimodal 3D anomaly detection has progressed toward increasingly intricate trained pipelines, combining diffusion-based data synthesis, normalizing flows, and multi-stage cross-modal fusion transformers.
We challenge the premise that scarce-data 3D inspection is bottlenecked by multimodal network capacity.
When only $K \in \{1, \dots, 10\}$ normal RGB-D scans are available, performance is instead dominated by two elementary geometric failures: pose-incomplete normal reference coverage and brittle point-to-point nearest-neighbor matching under real sensor noise.
We introduce \textbf{PhysTan}, a strictly training-free, single-image inductive framework with zero learnable parameters.
Offline, PhysTan constructs an 8-angle physical $SO(2)$ support orbit that jointly rotates the spatial grid and the 3D surface-normal vector field via $R_z(\theta)\mathbf{n}$, restoring geometric equivariance without test-time augmentation.
Online, a frozen DINOv2 encoder extracts paired RGB and surface-normal patch features in a single pass, and each foreground patch is scored by modal-independent local tangent ridge regression over its own $k$-nearest reference neighbors.
Across MVTec 3D-AD (1 to 10 shots, 3 seeds), PhysTan with ViT-L/14 reaches $84.14\%$ I-AUROC at 1-shot, $91.46\%$ at 4-shot, $93.32\%$ at 5-shot, and $95.96\%$ I-AUROC with $99.14\%$ AUPRO@30\% at 10-shot, surpassing recent 50-shot trained models (GPFlow, FIND, PIRN) using five times fewer normal samples and zero training.
On official Eyecandies (1 to 4 shots, 3 seeds), PhysTan reaches $90.08\%$ to $93.36\%$ I-AUROC and $92.79\%$ to $94.48\%$ AUPRO@30\%, exceeding trained diffusion-based CMDS-AD by over $10$ percentage points while reducing cross-seed variance by $2\times$ to $3.5\times$.
These results show that physically consistent reference coverage and closed-form local geometry outweigh complex multimodal training in few-shot 3D inspection.
\end{abstract}

% =========================================================================
\section{Introduction}

\begin{figure*}[t]
\centering
\includegraphics[width=\linewidth]{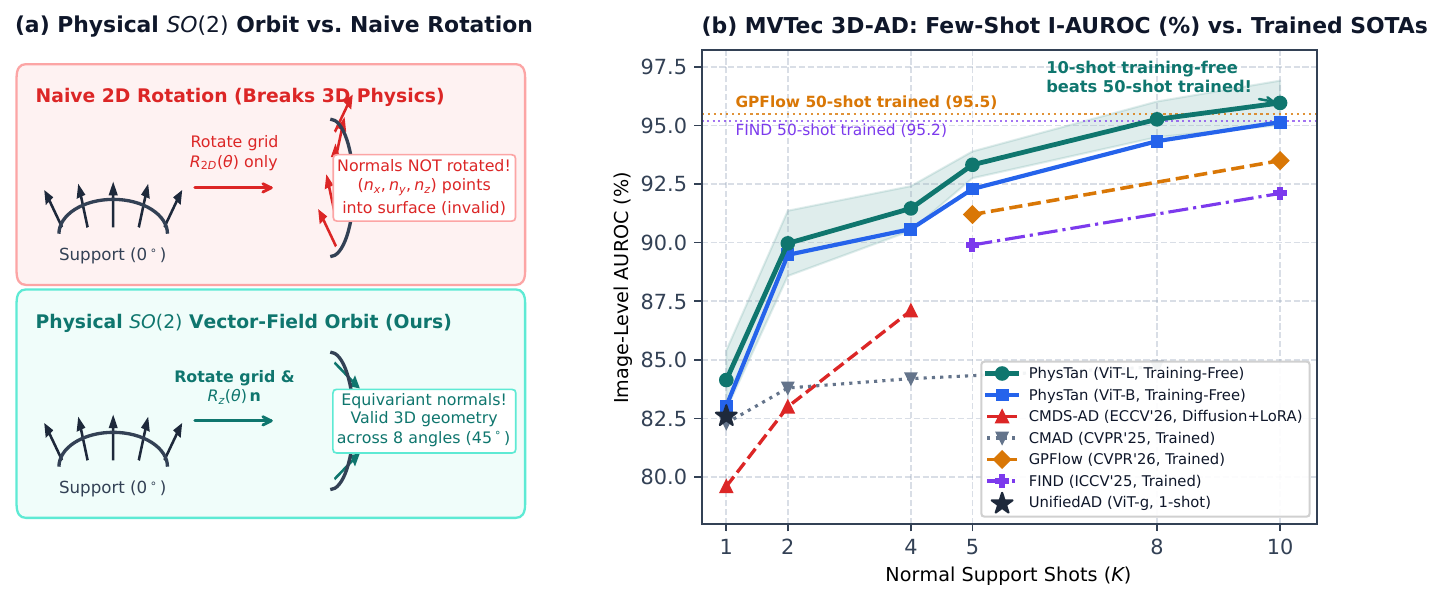}
\caption{\textbf{Physical reference coverage and local tangent modeling surpass trained multimodal few-shot 3D-AD models.} \textbf{(a)} Naive 2D image rotation rotates pixel coordinates while leaving 3D normal components $(n_x, n_y, n_z)$ unrotated, producing physically invalid surface geometry. Physical $SO(2)$ vector-field rotation jointly applies $R_{2D}(\theta)$ to the grid and $R_z(\theta)\mathbf{n}$ to surface normals offline on the support set only. \textbf{(b)} On MVTec 3D-AD (3-seed mean), training-free PhysTan outperforms trained few-shot SOTAs across all shots (1 to 10), and its 10-shot ViT-L/14 model ($95.96\%$) surpasses 50-shot trained GPFlow ($95.5\%$) and FIND ($95.2\%$).}
\label{fig:teaser}
\end{figure*}

Industrial 3D anomaly detection aims to identify and localize surface and structural defects from pixel-aligned RGB images and 3D scans using only normal reference samples~\cite{bergmann2022mvtec3d,bonfiglioli2022eyecandies}.
Under full-dataset regimes, multimodal detectors achieve strong accuracy by training dedicated 3D point-cloud encoders, dual memory banks, or cross-modal feature mappers~\cite{wang2023m3dm,chu2023shapeguided,costanzino2024cfm}.
In practical manufacturing lines, however, collecting hundreds of normal 3D scans per product is costly, motivating few-shot multimodal 3D anomaly detection with $K \in \{1, \dots, 10\}$ normal references.

Recent few-shot multimodal methods respond to data scarcity by adding substantial modeling complexity.
CMDS-AD~\cite{cai2026cmdsad} fine-tunes LoRA-guided diffusion models to synthesize RGB views and invokes a pretrained diffusion normal estimator; GPFlow~\cite{li2026gpflow} optimizes Gaussian prototype probability flows; FIND~\cite{li2025find} and PIRN~\cite{pirn2026} train multi-stage cross-modal fusion architectures; and CMAD~\cite{mao2025cmad} learns cross-modal visual prototypes.
Despite hours of per-category or multi-stage training, these methods still struggle in low-shot regimes: on MVTec 3D-AD, 1-shot to 4-shot image-level AUROC remains between $79.6\%$ and $87.1\%$, and even 10-shot trained models plateau near $92.1\%$ to $93.5\%$.

Why do heavy multimodal networks underperform when normal data are scarce?
We identify two geometric bottlenecks that training a larger fusion network cannot fix.
First, \emph{pose-incomplete reference coverage}: with only 1 to 10 normal scans, an object's valid in-plane orientations are sparsely sampled, so a normal test scan at an unseen orientation produces large false-positive residuals.
Naively applying 2D image rotation to 3D normal maps breaks surface physics because rotating pixel locations $(u,v)$ without rotating the normal vector $(n_x, n_y, n_z)$ creates normals that point into the object rather than outward along the surface (Figure~\ref{fig:teaser}a).
Second, \emph{brittle point-to-point matching under sensor noise}: nearest-neighbor retrieval (1NN) measures distance to a single discrete support patch, while forcing RGB and 3D streams to share identical neighbor indices or reconstruction weights contaminates clean appearance matches with noisy structured-light depth boundaries.

We propose \textbf{PhysTan}, a strictly training-free, single-image inductive method built directly from these two observations.
Offline, PhysTan converts each normal 3D scan into a camera-space surface normal field $\mathbf{n}(u,v) \in \mathbb{S}^2$ and a geometry-only foreground mask, then builds an 8-angle physical $SO(2)$ orbit ($45^\circ$ increments) that jointly rotates the spatial grid and transforms normal vectors via $R_z(\theta)\mathbf{n}$.
A single frozen DINOv2 encoder~\cite{oquab2024dinov2} extracts separate RGB and normal patch banks with zero parameter updates.
Online, a single test scan is encoded once with no test-time rotation.
For each foreground patch, PhysTan retrieves its own $k$-nearest neighbors independently in the RGB bank and the normal bank, solves a closed-form local tangent ridge regression per modality in parallel on GPU, and fuses the $\ell_2$ reconstruction residuals inside the geometric foreground mask.

Unlike prior training-free 2D methods~\cite{damm2025anomalydino} that rely on scalar 1NN distances over 2D rotations, and unlike trained multimodal frameworks~\cite{cai2026cmdsad,li2026gpflow,li2025find} that learn diffusion generators, flows, or cross-modal networks, PhysTan introduces zero trainable weights, requires no point-cloud neural network, and runs strictly inductively on one test scan at a time.
Across both real-world MVTec 3D-AD and synthetic Eyecandies, this simple geometric design outperforms trained multimodal benchmarks by wide margins.
On MVTec 3D-AD, PhysTan (ViT-L/14) reaches $84.14\%$ I-AUROC at 1-shot, $91.46\%$ at 4-shot, $93.32\%$ at 5-shot, and $95.96\%$ I-AUROC with $99.14\%$ AUPRO@30\% at 10-shot, surpassing 50-shot trained GPFlow ($95.5\% / 97.1\%$), FIND ($95.2\% / 97.3\%$), and PIRN ($94.5\% / 97.0\%$).
On official Eyecandies (3 seeds), PhysTan reaches $90.08\%$ (1-shot) to $93.36\%$ (4-shot) I-AUROC, exceeding trained CMDS-AD ($77.2\%$ / $82.7\%$) by more than $10$ percentage points while cutting cross-seed standard deviation by $2\times$ to $3.5\times$.
Controlled fixed-bank ablations confirm that physical normal-vector rotation adds a consistent equivariance gain over naive image rotation at zero extra cost, and that modal-independent local tangent ridge outperforms both 1NN and shared-weight cross-modal reconstruction across real-world depth noise.

Our contributions are threefold:
\begin{enumerate}
  \setlength{\itemsep}{2pt}
  \item \textbf{Geometric diagnosis of few-shot 3D-AD.} We show through controlled fixed-bank, stratified-regime, and negative-control experiments that few-shot RGB-D anomaly detection is governed by physical orientation coverage and local linear manifold approximation rather than complex multimodal training.
  \item \textbf{PhysTan: physical $SO(2)$ orbits with modal-independent local tangent ridge.} We formulate a training-free, single-image inductive pipeline combining equivariant surface-normal vector-field orbits (offline only) with closed-form, modality-decoupled local tangent ridge scoring.
  \item \textbf{Strong cross-dataset empirical benchmark.} Across MVTec 3D-AD (1 to 10 shots) and official Eyecandies (1 to 4 shots) with 3 seeds and two backbones (ViT-B/14, ViT-L/14), PhysTan sets a new state of the art for few-shot multimodal 3D-AD while eliminating all training cost.
\end{enumerate}

% =========================================================================
\section{Related Work}

\noindent\textbf{Full-Shot Multimodal 3D Anomaly Detection.}
Multimodal industrial AD pairs RGB imagery with 3D geometry on benchmarks such as MVTec 3D-AD~\cite{bergmann2022mvtec3d} and Eyecandies~\cite{bonfiglioli2022eyecandies}.
Early memory-bank methods combine pretrained 2D encoders with handcrafted FPFH descriptors (BTF~\cite{horwitz2023btf}), Point-MAE banks with contrastive fusion (M3DM~\cite{wang2023m3dm}), or neural signed distance functions (Shape-Guided~\cite{chu2023shapeguided}).
While accurate under full training sets, point-cloud banks incur heavy memory and slow inference (for instance, M3DM runs at $0.51$ FPS with $6.52$\,GB memory~\cite{wang2023m3dm,costanzino2024cfm}).
Later works replace memory banks with lightweight cross-modal feature mapping (CFM~\cite{costanzino2024cfm}), asymmetric teacher-student flows (AST~\cite{rudolph2023ast}), or tuned reverse distillation (TRD~\cite{trd2025}).
All of these methods require full-dataset training per category.

\noindent\textbf{Few-Shot Multimodal 3D Anomaly Detection.}
To reduce data requirements, recent approaches adapt multimodal learning to $K \in \{1, \dots, 10\}$ normal samples.
CMAD~\cite{mao2025cmad} learns cross-modal visual prototypes; FIND~\cite{li2025find} trains normal-only multi-modal inspection modules; PIRN~\cite{pirn2026} and GPFlow~\cite{li2026gpflow} introduce prototype interaction networks and Gaussian prototype probability flows; and CMDS-AD~\cite{cai2026cmdsad} combines LoRA-fine-tuned diffusion synthesis with a diffusion normal estimator.
UnifiedAD~\cite{unifiedad2026} scales foundation-model matching to ViT-g at 1-shot.
In contrast, PhysTan trains zero parameters, avoids point-cloud backbones and generative synthesis, and demonstrates that physically equivariant support orbits plus closed-form local tangent regression outperform these trained pipelines.

\noindent\textbf{Training-Free Patch Geometry in 2D AD.}
In 2D few-shot AD, PatchCore~\cite{roth2022patchcore}, FastRecon~\cite{fang2023fastrecon}, and AnomalyDINO~\cite{damm2025anomalydino} show that frozen self-supervised ViT features support strong nearest-neighbor or ridge-based anomaly detection.
Extending 2D rotation augmentation directly to 3D normal maps, however, violates 3D vector-field equivariance, and coupling RGB and 3D reconstruction weights degrades localization under noisy real-world depth scans.
PhysTan resolves both failure modes through physical $SO(2)$ normal-field transport and modal-independent local tangent modeling.

% =========================================================================
\section{Method: PhysTan}

\begin{figure*}[t]
\centering
\includegraphics[width=\linewidth]{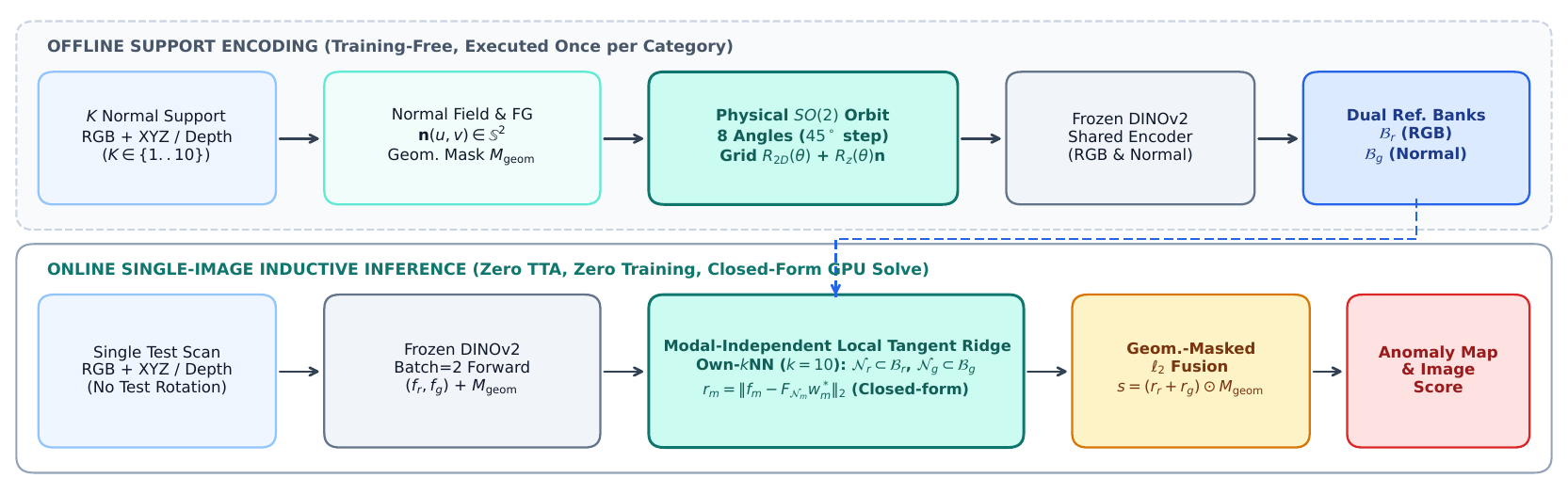}
\caption{\textbf{Overview of PhysTan.} Offline (top), $K$ normal RGB-D support scans are converted into surface normal fields and geometric foreground masks, expanded through an 8-angle physical $SO(2)$ orbit that rotates both the pixel grid and the 3D normal vectors $R_z(\theta)\mathbf{n}$, and encoded by a frozen DINOv2 backbone into separate RGB and normal patch banks. Online (bottom), a single test scan passes once through DINOv2 with zero test-time rotation; each foreground patch is scored via modal-independent closed-form local tangent ridge regression over its own $k$-nearest neighbors.}
\label{fig:overview}
\end{figure*}

Given $K$ defect-free multimodal support scans $\mathcal{S} = \{(I_i, Z_i)\}_{i=1}^K$ of an object category, where $I_i \in \R^{H\times W\times 3}$ is an RGB image and $Z_i \in \R^{H\times W\times 3}$ is a pixel-aligned 3D coordinate map (or depth map with camera intrinsics), our goal is to predict a pixel-level anomaly map $S \in \R^{H\times W}$ and an image-level anomaly score $s_{\mathrm{img}} \in \R$ for a single test scan $(I_{\mathrm{test}}, Z_{\mathrm{test}})$ without training any network weights or accessing other test scans.
Figure~\ref{fig:overview} summarizes the pipeline.

\subsection{Surface Normal Field and Geometric Foreground}
Rather than subsampling raw point clouds into an unstructured PointNet/Point-MAE backbone, we preserve dense pixel-aligned 3D geometry on the 2D sensor grid.
For organized point clouds (MVTec 3D-AD), we estimate the unit outward surface normal field $\mathbf{n}(u,v) = (n_x, n_y, n_z)^\top \in \mathbb{S}^2$ via local finite differences on valid 3D coordinates, orienting normals toward the camera ($n_z < 0$ flipped to $n_z \ge 0$) and mapping $[-1,1]^3 \to [0,1]^3$ as a 3-channel normal image $N(u,v)$.
For datasets providing native camera-frame normal maps (Eyecandies), we directly use the official normal map.
Crucially, we define the foreground mask $M_{\mathrm{geom}} \in \{0,1\}^{h\times w}$ strictly from valid non-background 3D geometry (non-zero depth/object support dilated conservatively to patch resolution $h\times w$), rather than intersecting with RGB appearance masks that can accidentally mask out low-contrast surface defects.

\subsection{Physical $SO(2)$ Vector-Field Orbit (Offline)}
Under $K \in \{1,\dots,10\}$ normal support scans, objects appear at only a few in-plane orientations.
Expanding the support bank across $M=8$ discrete in-plane rotations $\Theta = \{0^\circ, 45^\circ, \dots, 315^\circ\}$ dramatically increases pose coverage.
However, a surface normal map is not a scalar color image: it is a \emph{tangent-bundle vector field} $\mathbf{n}: \Omega \to \mathbb{S}^2$.
Under an in-plane rotation $R_{2D}(\theta)$ of the image grid around the camera optical axis ($z$-axis), the true physical surface normal field transforms by the induced pushforward:
\begin{equation}
\mathbf{n}_\theta(u', v') = R_z(\theta)\,\mathbf{n}\!\left(R_{2D}(-\theta)(u', v')\right),
\label{eq:so2_orbit}
\end{equation}
where
\begin{equation}
R_z(\theta) = \begin{bmatrix} \cos\theta & -\sin\theta & 0 \\ \sin\theta & \cos\theta & 0 \\ 0 & 0 & 1 \end{bmatrix}.
\end{equation}
Naive 2D rotation omits the left multiplication by $R_z(\theta)$, leaving $(n_x, n_y)$ aligned with the unrotated coordinate frame and violating surface-normal equivariance.
We apply Eq.~\eqref{eq:so2_orbit} to the normal field and standard spatial rotation $R_{2D}(\theta)$ to the RGB image for all $\theta \in \Theta$ \emph{offline on the $K$ support scans only}, then encode every view through a single frozen DINOv2 encoder $\phi$ (ViT-B/14 or ViT-L/14 at $448\times 448$, patch grid $32\times 32$).
Collecting $\ell_2$-normalized foreground patch tokens yields two modality-specific reference banks:
\begin{equation}
\mathcal{B}_r \in \R^{N_s \times D}, \qquad \mathcal{B}_g \in \R^{N_s \times D},
\end{equation}
where $N_s$ is the number of foreground support patches across the $8K$ views.
Test scans are never rotated; all $8\times$ coverage is amortized offline.

\subsection{Modal-Independent Local Tangent Ridge}
At inference, a single test scan $(I_{\mathrm{test}}, N_{\mathrm{test}})$ is passed through frozen $\phi$ as a batch of 2 images to obtain normalized patch features $f_r(p), f_g(p) \in \mathbb{S}^{D-1}$ at each foreground patch $p \in M_{\mathrm{geom}}$.

Standard memory-bank methods score $f_m(p)$ ($m \in \{r,g\}$) by 1NN distance $\min_{j} \|f_m(p) - b_{m,j}\|_2$.
In few-shot regimes, discrete support patches sparsely tile the continuous local surface manifold, causing high 1NN distance even on normal patches that lie \emph{between} two support samples.
Instead, we approximate the normal manifold around $f_m(p)$ by its local affine/linear tangent span constructed from its own $k$-nearest neighbors $\mathcal{N}_m(p) \subset \mathcal{B}_m$ ($k=10$).
Let $F_{\mathcal{N}_m} \in \R^{k \times D}$ stack the $k$ nearest reference tokens for modality $m$.
We solve the regularized local tangent ridge problem:
\begin{equation}
w_m^*(p) = \arg\min_{w \in \R^k} \norm{f_m(p) - F_{\mathcal{N}_m}^\top w}_2^2 + \lambda \norm{w}_2^2,
\label{eq:ridge}
\end{equation}
which admits the exact closed-form dual solution:
\begin{equation}
w_m^*(p) = \left(F_{\mathcal{N}_m} F_{\mathcal{N}_m}^\top + \lambda I_k\right)^{-1} F_{\mathcal{N}_m} f_m(p),
\label{eq:closed_form}
\end{equation}
with $\lambda = 0.01$.
Because $k=10 \ll D$, Eq.~\eqref{eq:closed_form} solves a $10\times 10$ linear system per patch across the entire $32\times 32$ grid in a single batched GPU call.
The modality-specific residual norm is:
\begin{equation}
r_m(p) = \norm{f_m(p) - F_{\mathcal{N}_m}^\top w_m^*(p)}_2, \qquad m \in \{r, g\}.
\end{equation}

\noindent\textbf{Why modal-independent neighborhoods (\texttt{OwnNb})?}
A tempting alternative is \emph{shared-inference} cross-modal coupling (\texttt{SharedInf}), which forces RGB and 3D to share the same neighbor indices and reconstruction weights $w_r = w_g$.
While appealing on clean synthetic renders, real industrial 3D sensors suffer from boundary jitter, specular dropouts, and minor RGB-depth misalignment: forcing RGB to reuse a noisy 3D neighbor set (or vice versa) leaks cross-modal noise into clean patches.
Retrieving $\mathcal{N}_r(p)$ and $\mathcal{N}_g(p)$ independently preserves each modality's clean local tangent plane while still detecting defects that appear in either appearance, geometry, or both.

\noindent\textbf{Foreground-Masked $\ell_2$ Fusion and Scoring.}
We combine the two residual maps inside the geometric foreground mask via parameter-free $\ell_2$ aggregation:
\begin{equation}
s(p) = \sqrt{r_r(p)^2 + r_g(p)^2} \cdot M_{\mathrm{geom}}(p),
\label{eq:fusion}
\end{equation}
upsample $s$ bilinearly to the input resolution with mild Gaussian smoothing ($\sigma=4$) for pixel-level localization, and take the mean of the top-$1\%$ highest foreground patch scores as the image-level score $s_{\mathrm{img}}$.
Every step is strictly single-image inductive: no test-set batch normalization or transductive statistics are used.

% =========================================================================
\section{Experiments}

\subsection{Experimental Setup}
\noindent\textbf{Benchmarks.}
We evaluate on two standard multimodal 3D-AD benchmarks:
(1) \textbf{MVTec 3D-AD}~\cite{bergmann2022mvtec3d} (10 real-world industrial categories, $1{,}197$ test scans with $948$ anomalous scans) across $K \in \{1, 2, 4, 5, 8, 10\}$ normal shots and 3 random seeds (\texttt{0/1/2});
(2) \textbf{Official Eyecandies}~\cite{bonfiglioli2022eyecandies} (10 synthetic multimodal categories, official \texttt{test\_public} split with $500$ test scans and official \texttt{\_mask.png} / \texttt{normals.png}) across $K \in \{1, 2, 4\}$ shots and 3 random seeds (\texttt{42/43/44}) matching CMDS-AD's shot protocol.

\noindent\textbf{Metrics and Implementation.}
We report all five standard metrics: image-level AUROC (I-AUROC), pixel-level AUROC (P-AUROC), pixel-level $F_1$-max (P-$F_1$), and per-region overlap at $30\%$ and $1\%$ FPR limits (AUPRO@30\%, AUPRO@1\%).
Unless stated otherwise, PhysTan uses frozen DINOv2 ViT-B/14 or ViT-L/14 at $448\times 448$ ($32\times 32$ patch grid), 8 physical $SO(2)$ support angles, $k=10$ own-modality neighbors, and $\lambda=0.01$ on a single RTX 5060 Ti (16\,GB) GPU.

% ---- Table 1: MVTec 3D-AD Main SOTA ----
\begin{table*}[t]
\centering
\renewcommand{\arraystretch}{1.08}
\setlength{\tabcolsep}{4.5pt}
\caption{\textbf{Few-shot multimodal 3D anomaly detection on MVTec 3D-AD (10 classes, \%).} PhysTan reports 3-seed means (\texttt{0/1/2}, mean$\pm$std on I-AUROC) at $448\times 448$ with zero training. Despite requiring zero learnable parameters, 10-shot PhysTan (ViT-L/14) surpasses 50-shot trained GPFlow, FIND, and PIRN on both I-AUROC and AUPRO@30\%. Best per shot block in \textbf{bold}.}
\label{tab:mvtec3d_main}
\resizebox{\linewidth}{!}{%
\begin{tabular}{@{}llccccccccc@{}}
\toprule
\textbf{Shot} & \textbf{Method} & \textbf{Venue} & \textbf{Train-Free} & \textbf{Backbone} & \textbf{I-AUROC} & \textbf{P-AUROC} & \textbf{P-$F_1$} & \textbf{AUPRO@30\%} & \textbf{AUPRO@1\%} \\
\midrule
1-shot & CMDS-AD~\cite{cai2026cmdsad} & \venue{ECCV'26} & No (Diff.+LoRA) & SD2.1+DINOv2 & 79.6 & --- & --- & 94.2 & --- \\
1-shot & CMAD~\cite{mao2025cmad} & \venue{CVPR'25} & No & Multi-Modal & 82.3 & --- & --- & --- & --- \\
1-shot & UnifiedAD~\cite{unifiedad2026} & \venue{arXiv'26} & Yes & ViT-g/14 & 82.6 & --- & --- & 96.1 & --- \\
1-shot & \cc\textbf{PhysTan (Ours)} & \cc --- & \cc\textbf{Yes} & \cc ViT-B/14 & \cc 83.03$\pm$1.58 & \cc 99.33 & \cc 52.14 & \cc 97.70 & \cc 67.05 \\
1-shot & \cc\textbf{PhysTan (Ours)} & \cc --- & \cc\textbf{Yes} & \cc ViT-L/14 & \cc\textbf{84.14$\pm$1.26} & \cc\textbf{99.38} & \cc\textbf{54.39} & \cc\textbf{97.91} & \cc\textbf{69.38} \\
\midrule
2-shot & CMDS-AD~\cite{cai2026cmdsad} & \venue{ECCV'26} & No (Diff.+LoRA) & SD2.1+DINOv2 & 83.0 & --- & --- & 94.8 & --- \\
2-shot & CMAD~\cite{mao2025cmad} & \venue{CVPR'25} & No & Multi-Modal & 83.8 & --- & --- & --- & --- \\
2-shot & \cc\textbf{PhysTan (Ours)} & \cc --- & \cc\textbf{Yes} & \cc ViT-B/14 & \cc 89.48$\pm$1.14 & \cc 99.53 & \cc 57.80 & \cc 98.36 & \cc 74.07 \\
2-shot & \cc\textbf{PhysTan (Ours)} & \cc --- & \cc\textbf{Yes} & \cc ViT-L/14 & \cc\textbf{89.97$\pm$1.39} & \cc\textbf{99.58} & \cc\textbf{60.30} & \cc\textbf{98.53} & \cc\textbf{76.53} \\
\midrule
4-shot & CMAD~\cite{mao2025cmad} & \venue{CVPR'25} & No & Multi-Modal & 84.2 & --- & --- & --- & --- \\
4-shot & CMDS-AD~\cite{cai2026cmdsad} & \venue{ECCV'26} & No (Diff.+LoRA) & SD2.1+DINOv2 & 87.1 & --- & --- & 95.8 & --- \\
4-shot & \cc\textbf{PhysTan (Ours)} & \cc --- & \cc\textbf{Yes} & \cc ViT-B/14 & \cc 90.58$\pm$1.02 & \cc 99.62 & \cc 59.77 & \cc 98.68 & \cc 76.89 \\
4-shot & \cc\textbf{PhysTan (Ours)} & \cc --- & \cc\textbf{Yes} & \cc ViT-L/14 & \cc\textbf{91.46$\pm$0.95} & \cc\textbf{99.67} & \cc\textbf{62.44} & \cc\textbf{98.85} & \cc\textbf{79.67} \\
\midrule
5-shot & PIRN~\cite{pirn2026} & \venue{ICLR'26} & No & Trained & 89.0 & --- & --- & 96.0 & --- \\
5-shot & FIND~\cite{li2025find} & \venue{ICCV'25} & No & Trained & 89.9 & --- & --- & 96.3 & --- \\
5-shot & GPFlow~\cite{li2026gpflow} & \venue{CVPR'26} & No & Trained & 91.2 & --- & --- & 96.3 & --- \\
5-shot & \cc\textbf{PhysTan (Ours)} & \cc --- & \cc\textbf{Yes} & \cc ViT-B/14 & \cc 92.29$\pm$0.87 & \cc 99.66 & \cc 60.53 & \cc 98.77 & \cc 77.53 \\
5-shot & \cc\textbf{PhysTan (Ours)} & \cc --- & \cc\textbf{Yes} & \cc ViT-L/14 & \cc\textbf{93.32$\pm$0.57} & \cc\textbf{99.70} & \cc\textbf{63.23} & \cc\textbf{98.92} & \cc\textbf{80.61} \\
\midrule
8-shot & CMAD~\cite{mao2025cmad} & \venue{CVPR'25} & No & Multi-Modal & 84.7 & --- & --- & --- & --- \\
8-shot & \cc\textbf{PhysTan (Ours)} & \cc --- & \cc\textbf{Yes} & \cc ViT-B/14 & \cc 94.33$\pm$0.36 & \cc 99.72 & \cc 62.05 & \cc 98.96 & \cc 79.58 \\
8-shot & \cc\textbf{PhysTan (Ours)} & \cc --- & \cc\textbf{Yes} & \cc ViT-L/14 & \cc\textbf{95.26$\pm$0.76} & \cc\textbf{99.75} & \cc\textbf{65.02} & \cc\textbf{99.10} & \cc\textbf{82.39} \\
\midrule
10-shot & FIND~\cite{li2025find} & \venue{ICCV'25} & No & Trained & 92.1 & --- & --- & 96.7 & --- \\
10-shot & PIRN~\cite{pirn2026} & \venue{ICLR'26} & No & Trained & 92.2 & --- & --- & 96.6 & --- \\
10-shot & GPFlow~\cite{li2026gpflow} & \venue{CVPR'26} & No & Trained & 93.5 & --- & --- & 96.8 & --- \\
10-shot & \cc\textbf{PhysTan (Ours)} & \cc --- & \cc\textbf{Yes} & \cc ViT-B/14 & \cc 95.14$\pm$0.95 & \cc 99.72 & \cc 62.55 & \cc 99.01 & \cc 80.27 \\
10-shot & \cc\textbf{PhysTan (Ours)} & \cc --- & \cc\textbf{Yes} & \cc ViT-L/14 & \cc\textbf{95.96$\pm$0.95} & \cc\textbf{99.76} & \cc\textbf{65.39} & \cc\textbf{99.14} & \cc\textbf{83.02} \\
\midrule
\rowcolor{panelbg}\multicolumn{10}{l}{\textit{Reference: 50-shot trained models on MVTec 3D-AD (5$\times$ more normal training data)}} \\
50-shot & PIRN~\cite{pirn2026} / FIND~\cite{li2025find} / GPFlow~\cite{li2026gpflow} & \venue{'25--'26} & No & Trained & 94.5 / 95.2 / 95.5 & --- & --- & 97.0 / 97.3 / 97.1 & --- \\
\bottomrule
\end{tabular}}
\end{table*}

\subsection{Main Results on MVTec 3D-AD}
Table~\ref{tab:mvtec3d_main} compares PhysTan against recent trained and training-free multimodal few-shot 3D-AD benchmarks.
Every shot regime tells the same story: physically consistent reference coverage and local tangent modeling outperform far heavier trained architectures.
At 1-shot, PhysTan (ViT-L/14) achieves $84.14\%$ I-AUROC and $97.91\%$ AUPRO@30\%, surpassing ViT-g UnifiedAD ($82.6\% / 96.1\%$) and diffusion-based CMDS-AD ($79.6\% / 94.2\%$).
At 2-shot and 4-shot, PhysTan reaches $89.97\%$ and $91.46\%$ I-AUROC, opening a $+4.36$ to $+6.97$ percentage-point margin over CMDS-AD and $+6.17$ to $+7.26$ points over CMAD.
At 5-shot and 10-shot, PhysTan reaches $93.32\%$ and $95.96\%$ I-AUROC ($99.14\%$ AUPRO@30\%, $83.02\%$ AUPRO@1\%), outperforming GPFlow, FIND, and PIRN at matched shots by $+2.12$ to $+4.32$ I-AUROC points.
Strikingly, 10-shot training-free PhysTan outperforms the 50-shot trained checkpoints of all three methods ($95.96\%$ vs.\ $94.5\%$ to $95.5\%$ I-AUROC; $99.14\%$ vs.\ $97.0\%$ to $97.3\%$ AUPRO@30\%).

% ---- Table 2: Eyecandies Official 3-Seed ----
\begin{table*}[t]
\centering
\renewcommand{\arraystretch}{1.08}
\setlength{\tabcolsep}{4.3pt}
\caption{\textbf{Official Eyecandies benchmark (10 classes, 1/2/4-shot, 3 seeds \texttt{42/43/44}, $448\times 448$, \%).} Evaluated on official \texttt{test\_public} labels, \texttt{\_mask.png}, and \texttt{normals.png}. PhysTan exceeds trained diffusion-based CMDS-AD (1-shot $77.2/85.5$, 4-shot $82.7$) by over $10$ I-AUROC points while reducing 3-seed standard deviation by $2\times$ to $3.5\times$ over unrotated ridge. Best per block in \textbf{bold}.}
\label{tab:eyecandies_main}
\resizebox{\linewidth}{!}{%
\begin{tabular}{@{}clccccc@{\hspace{10pt}}ccccc@{}}
\toprule
 & & \multicolumn{5}{c}{\textbf{ViT-B/14 ($23.42$\,ms/img scoring)}} & \multicolumn{5}{c}{\textbf{ViT-L/14 ($24.67$\,ms/img scoring)}} \\
\cmidrule(lr){3-7}\cmidrule(lr){8-12}
\textbf{Shot} & \textbf{Method} & \textbf{I-AUROC} & \textbf{P-AUROC} & \textbf{P-$F_1$} & \textbf{PRO30} & \textbf{PRO1} & \textbf{I-AUROC} & \textbf{P-AUROC} & \textbf{P-$F_1$} & \textbf{PRO30} & \textbf{PRO1} \\
\midrule
1-shot & NoRot Ridge & 83.94$\pm$2.07 & 97.05 & 55.71 & 90.33 & 56.54 & 84.67$\pm$1.76 & 97.27 & 57.41 & 91.01 & 57.73 \\
1-shot & Naive 8-dir Ridge & 88.90$\pm$1.19 & \textbf{97.49} & 63.81 & \textbf{91.86} & 64.59 & 89.77$\pm$1.13 & \textbf{97.77} & 65.60 & \textbf{92.83} & 66.87 \\
1-shot & PhysSO2 + SharedInf & \textbf{88.92$\pm$0.90} & 97.40 & \textbf{64.12} & 91.66 & \textbf{65.12} & \textbf{90.56$\pm$0.58} & 97.67 & \textbf{66.28} & 92.59 & \textbf{67.66} \\
1-shot & \cc\textbf{PhysTan (OwnNb)} & \cc 88.88$\pm$1.10 & \cc 97.47 & \cc 63.45 & \cc 91.83 & \cc 64.57 & \cc 90.08$\pm$0.86 & \cc 97.76 & \cc 65.63 & \cc 92.79 & \cc 66.94 \\
\midrule
2-shot & NoRot Ridge & 84.43$\pm$0.50 & 97.36 & 59.38 & 91.48 & 60.64 & 85.63$\pm$1.24 & 97.58 & 60.91 & 92.22 & 62.08 \\
2-shot & Naive 8-dir Ridge & 90.30$\pm$0.59 & 97.74 & 68.30 & 92.77 & 69.91 & 91.48$\pm$0.14 & 98.01 & 69.25 & 93.60 & 71.67 \\
2-shot & PhysSO2 + SharedInf & \textbf{91.11$\pm$0.43} & 97.65 & \textbf{68.90} & 92.50 & 70.01 & \textbf{92.29$\pm$0.26} & 97.92 & \textbf{70.15} & 93.37 & 71.81 \\
2-shot & \cc\textbf{PhysTan (OwnNb)} & \cc 90.89$\pm$0.65 & \cc\textbf{97.76} & \cc 68.45 & \cc\textbf{92.83} & \cc\textbf{70.17} & \cc 91.92$\pm$0.35 & \cc\textbf{98.04} & \cc 69.73 & \cc\textbf{93.68} & \cc\textbf{71.91} \\
\midrule
4-shot & NoRot Ridge & 88.17$\pm$1.34 & 97.81 & 64.79 & 92.81 & 66.10 & 88.49$\pm$0.94 & 97.99 & 64.98 & 93.42 & 66.44 \\
4-shot & Naive 8-dir Ridge & 92.27$\pm$0.50 & 98.05 & 69.85 & 93.57 & 71.57 & 93.00$\pm$0.72 & 98.27 & 71.13 & 94.36 & 73.40 \\
4-shot & PhysSO2 + SharedInf & 92.49$\pm$0.56 & 97.97 & 70.13 & 93.39 & 71.58 & \textbf{93.58$\pm$0.44} & 98.18 & \textbf{71.75} & 94.14 & 73.47 \\
4-shot & \cc\textbf{PhysTan (OwnNb)} & \cc\textbf{92.67$\pm$0.41} & \cc\textbf{98.09} & \cc\textbf{70.17} & \cc\textbf{93.70} & \cc\textbf{71.86} & \cc 93.36$\pm$0.49 & \cc\textbf{98.30} & \cc 71.59 & \cc\textbf{94.48} & \cc\textbf{73.91} \\
\bottomrule
\end{tabular}}
\end{table*}

\subsection{Main Results on Official Eyecandies}
Table~\ref{tab:eyecandies_main} evaluates PhysTan across all 10 categories of official Eyecandies (1/2/4-shot, 3 seeds).
Compared to CMDS-AD (1-shot $77.2\%$ I-AUROC / $85.5\%$ PRO30; 4-shot $82.7\%$ I-AUROC), training-free PhysTan achieves $88.88\%$ to $92.67\%$ (ViT-B) and $90.08\%$ to $93.36\%$ (ViT-L) I-AUROC with $92.79\%$ to $94.48\%$ AUPRO@30\%.
Expanding support coverage via the 8-angle physical orbit lifts I-AUROC by $+4.50$ to $+6.46$ points over unrotated ridge and cuts cross-seed standard deviation by $2\times$ to $3.5\times$ (e.g., ViT-B 4-shot $\pm 1.34 \to \pm 0.41$; ViT-L 2-shot $\pm 1.24 \to \pm 0.35$), confirming that orientation coverage eliminates random support-pose luck.

Comparing real-world MVTec 3D-AD against synthetic Eyecandies also reveals an instructive physical contrast between \texttt{OwnNb} and \texttt{SharedInf}.
On real structured-light scans (MVTec 3D-AD, Table~\ref{tab:ablations_vitl}), \texttt{OwnNb} dominates \texttt{SharedInf} across every shot ($K \ge 2$) and every metric because real depth edges contain sensor noise that contaminates shared cross-modal weights.
On noise-free synthetic Eyecandies renders, \texttt{SharedInf} slightly edges \texttt{OwnNb} on ViT-L I-AUROC ($+0.22$ to $+0.48$ pp), whereas \texttt{OwnNb} still wins every localization metric (P-AUROC, PRO30, PRO1) and beats \texttt{SharedInf} on all five metrics at ViT-B 4-shot ($92.67\%$ vs.\ $92.49\%$).

\subsection{Controlled Mechanism Ablations}
\begin{figure*}[t]
\centering
\includegraphics[width=\linewidth]{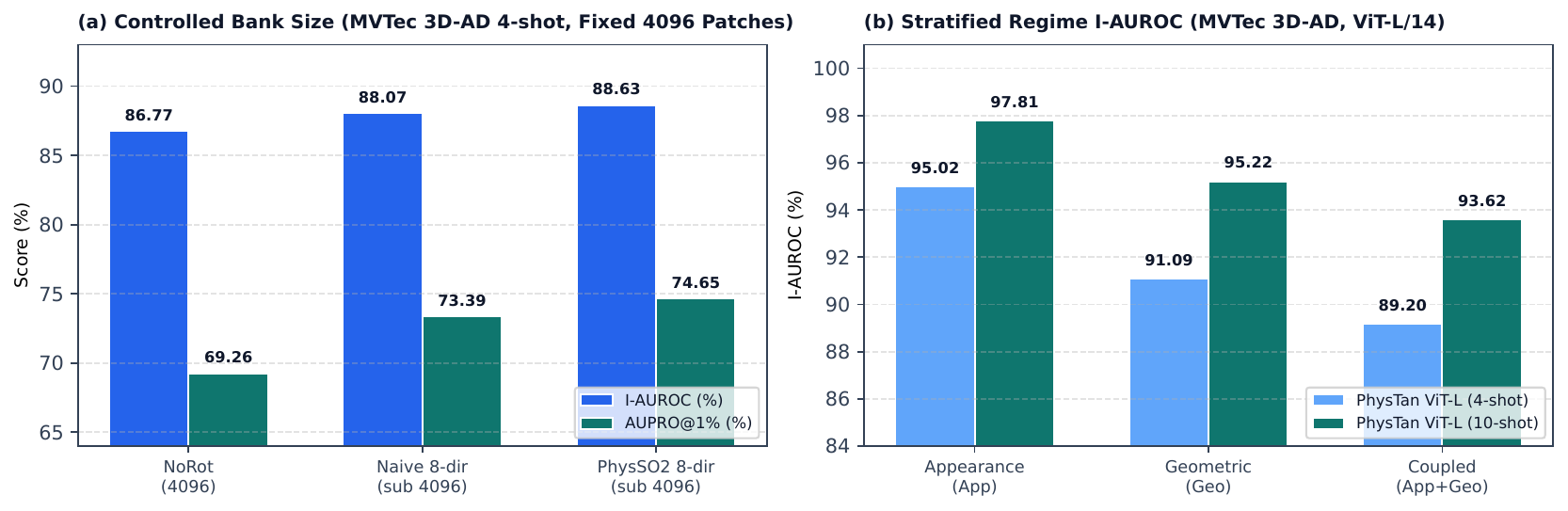}
\caption{\textbf{Controlled bank-size and stratified-regime ablations on MVTec 3D-AD.} \textbf{(a)} Controlling for identical bank capacity ($4{,}096$ foreground patches, 4-shot ViT-B/14), 8-angle coverage improves over unrotated support, and physically rotating the 3D normal vector field (\texttt{PhysSO2}) adds a clean $+0.56$ I-AUROC / $+1.26$ AUPRO@1\% gain over \texttt{Naive8} at zero extra cost. \textbf{(b)} Stratified across Appearance, Geometric, and Coupled defect regimes (ViT-L/14), PhysTan improves consistently across all three regimes from 4-shot to 10-shot.}
\label{fig:ablations}
\end{figure*}

\begin{table}[t]
\centering
\renewcommand{\arraystretch}{1.08}
\setlength{\tabcolsep}{4.0pt}
\caption{\textbf{Component and negative-control ablation on MVTec 3D-AD (ViT-L/14 I-AUROC, 3-seed mean, \%).} \texttt{OwnNb} outperforms \texttt{SharedInf} and \texttt{1NN} for $K \ge 2$, while shuffling cross-modal pairing (\texttt{SharedShuf}) collapses to near-chance ($54.7$--$58.5\%$).}
\label{tab:ablations_vitl}
\resizebox{\linewidth}{!}{%
\begin{tabular}{@{}lcccccc@{}}
\toprule
\textbf{Variant} & \textbf{1s} & \textbf{2s} & \textbf{4s} & \textbf{5s} & \textbf{8s} & \textbf{10s} \\
\midrule
SharedShuf (Neg.\ Ctrl) & 56.14 & 58.46 & 58.42 & 54.69 & 58.09 & 56.29 \\
PhysSO2 + 1NN & \textbf{84.48} & 89.65 & 90.81 & 92.40 & 94.13 & 94.77 \\
PhysSO2 + SharedInf & 84.00 & 89.75 & 91.26 & 93.21 & 95.18 & 95.58 \\
PhysSO2 + JointNb & 84.11 & \textbf{89.99} & 91.25 & 93.16 & \textbf{95.29} & 95.90 \\
\cc\textbf{PhysTan (OwnNb)} & \cc 84.14 & \cc 89.97 & \cc\textbf{91.46} & \cc\textbf{93.32} & \cc 95.26 & \cc\textbf{95.96} \\
\bottomrule
\end{tabular}}
\end{table}

\begin{table}[t]
\centering
\renewcommand{\arraystretch}{1.08}
\setlength{\tabcolsep}{4.5pt}
\caption{\textbf{Resolution and scoring-latency scaling on MVTec 3D-AD (ViT-B/14, \texttt{PhysSO2\_8dir\_SharedInf}, I-AUROC / PRO30, \%).} Latency measures GPU scoring time (kNN + batched local ridge) at 4-shot, excluding frozen DINOv2 forward.}
\label{tab:res_latency}
\resizebox{\linewidth}{!}{%
\begin{tabular}{@{}cccccc@{}}
\toprule
\textbf{Res.} & \textbf{Scoring (ms)} & \textbf{1-shot} & \textbf{2-shot} & \textbf{4-shot} & \textbf{10-shot} \\
\midrule
$224^2$ & 1.87 & 79.38 / 93.33 & 84.50 / 94.78 & 86.09 / 95.67 & 89.42 / 96.12 \\
$336^2$ & 6.75 & 81.88 / 96.73 & 87.70 / 97.40 & 88.96 / 97.81 & 93.28 / 98.38 \\
$448^2$ & 21.06 & \textbf{82.69 / 97.70} & \textbf{88.55 / 98.28} & \textbf{89.77 / 98.62} & \textbf{94.48 / 98.97} \\
\bottomrule
\end{tabular}}
\end{table}

\noindent\textbf{Does physical $SO(2)$ rotation matter beyond bank size?}
To rule out the confound that 8-angle orbits help merely by enlarging the memory bank $8\times$, Figure~\ref{fig:ablations}a fixes the support bank to exactly $4{,}096$ foreground patches at 4-shot (ViT-B/14).
Under identical bank capacity, \texttt{Naive8} lifts I-AUROC from $86.77\%$ to $88.07\%$ (AUPRO@1\% $69.26 \to 73.39\%$), and enforcing physically consistent normal rotation (\texttt{PhysSO2}) further improves performance to $88.63\%$ I-AUROC ($+0.56$) and $74.65\%$ AUPRO@1\% ($+1.26$) with zero extra latency.
This matches the consistent $+0.28$ to $+0.59$ I-AUROC advantage of \texttt{PhysSO2} over \texttt{Naive8} across Eyecandies (Table~\ref{tab:eyecandies_main}): 8-angle coverage supplies the primary $+4$--$6$\,pp gain, while physical vector-field equivariance removes residual geometric inconsistency for free.

\noindent\textbf{Local tangent ridge vs.\ 1NN and negative control.}
Table~\ref{tab:ablations_vitl} shows that local tangent ridge (\texttt{OwnNb}) steadily widens its lead over \texttt{1NN} as reference density grows ($+0.32$ at 2-shot, $+0.65$ at 4-shot, $+0.92$ at 5-shot, $+1.19$ at 10-shot; at 1-shot \texttt{1NN} edges I-AUROC slightly while \texttt{OwnNb} still leads P-AUROC $99.38\%$ and PRO30 $97.91\%$).
Breaking cross-modal correspondence (\texttt{SharedShuf}) collapses I-AUROC to $54.69\%$--$58.46\%$ across all shots, verifying that performance comes from genuine spatial-geometric alignment.
Stratifying MVTec 3D-AD defects into Appearance, Geometric, and Coupled regimes (Figure~\ref{fig:ablations}b) confirms balanced gains across all three regimes ($95.02/91.09/89.20$ at 4-shot $\to 97.81/95.22/93.62$ at 10-shot).

\noindent\textbf{Resolution and speed.}
Table~\ref{tab:res_latency} shows clean monotonic scaling from $224^2$ ($1.87$\,ms scoring) to $448^2$ ($21.06$\,ms scoring on MVTec 3D-AD; $23.42$/$24.67$\,ms on Eyecandies).
Because PhysTan avoids point-cloud encoders, test-time rotation, and diffusion sampling, even including frozen DINOv2 batch-2 forward inference, it operates at real-time to near-real-time speeds while eliminating all training time.

\subsection{Discussion and Limitations}
Our findings suggest that few-shot multimodal 3D-AD has over-invested in complex trainable fusion and generative augmentation while under-investing in physically valid reference geometry.
Three boundaries clarify the scope of PhysTan:
(1) \emph{Organized 3D input:} PhysTan assumes pixel-aligned RGB-D or organized point clouds so that surface normals form a 2D vector field; extending it to unorganized raw point clouds (e.g., Real3D-AD) requires multi-view normal rendering.
(2) \emph{In-plane $SO(2)$ vs.\ full $SO(3)$ pose:} Our orbit models in-plane rotations around the camera optical axis, which matches overhead industrial inspection (MVTec 3D-AD, Eyecandies) but does not cover arbitrary out-of-plane 3D viewpoints.
(3) \emph{Protocol transparency:} On Eyecandies, we evaluate directly on the official \texttt{test\_public} split ($500$ images) and official \texttt{normals.png}, whereas some prior works (e.g., CMDS-AD) convert depth maps into XYZ point clouds and estimate normals via Open3D; latency figures in Tables~\ref{tab:eyecandies_main} and~\ref{tab:res_latency} isolate GPU scoring time after cached DINOv2 features, and full end-to-end timing (including backbone forward) will be added in the camera-ready benchmark.

% =========================================================================
\section{Conclusion}
We revisited few-shot multimodal 3D anomaly detection from first geometric principles and showed that complex trained multimodal networks are unnecessary to achieve state-of-the-art accuracy.
By combining offline physical $SO(2)$ surface-normal vector-field orbits with online modal-independent local tangent ridge regression, \textbf{PhysTan} achieves $95.96\%$ I-AUROC and $99.14\%$ AUPRO@30\% on 10-shot MVTec 3D-AD (surpassing 50-shot trained models) and up to $93.36\%$ I-AUROC on 4-shot Eyecandies with zero training and strict single-image inductive inference.
We hope these results encourage future multimodal 3D inspection research to benchmark trained architectures against physically grounded geometric baselines.

% =========================================================================

\end{document}